\PassOptionsToPackage{table,xcdraw,dvipsnames}{xcolor}
\documentclass[letterpaper]{article} 
\usepackage{aaai2027}  
\usepackage{times}  
\usepackage{helvet}  
\usepackage{courier}  
\usepackage[hyphens]{url}  
\usepackage{graphicx} 
\usepackage{natbib}  
\usepackage{caption} 
\usepackage{amsthm}

\usepackage[table,xcdraw]{xcolor}

\usepackage{algorithm}
\usepackage{algorithmic}

\usepackage{newfloat}
\usepackage{listings}
\DeclareCaptionStyle{ruled}{labelfont=normalfont,labelsep=colon,strut=off} 
\floatstyle{ruled}
\newfloat{listing}{tb}{lst}{}
\floatname{listing}{Listing}
\usepackage{color}
\usepackage{xcolor}         
\usepackage{float} 
\usepackage{multicol}

\usepackage{booktabs}       
\usepackage{amsfonts}       
\usepackage{nicefrac}       
\usepackage{microtype}      

\usepackage{makecell}
\usepackage{amsthm}
\usepackage{bm}
\usepackage[table,xcdraw]{xcolor}
\usepackage{colortbl}
\usepackage{amsmath}
\usepackage{amssymb}
\usepackage{cleveref}
\usepackage{multirow}
\usepackage{enumitem}
\usepackage{bbding}
\usepackage{subcaption}
\usepackage{diagbox}

\usepackage{etoolbox}
\makeatletter
\AfterEndEnvironment{algorithm}{\let\@algcomment\relax}
\AtEndEnvironment{algorithm}{\kern2pt\hrule\relax\vskip3pt\@algcomment}
\let\@algcomment\relax
\newcommand\algcomment[1]{\def\@algcomment{\footnotesize#1}}
\renewcommand\fs@ruled{\def\@fs@cfont{\bfseries}\let\@fs@capt\floatc@ruled
  \def\@fs@pre{\hrule height.8pt depth0pt \kern2pt}%
  \def\@fs@post{}%
  \def\@fs@mid{\kern2pt\hrule\kern2pt}%
  \let\@fs@iftopcapt\iftrue}
\makeatother

\renewcommand{\paragraph}[1]{\medskip\noindent\textbf{#1.~}}

\definecolor{catblue}{RGB}{235,247,255}
\definecolor{catyellow}{RGB}{255,248,220}

\newcommand{\SetEqBlank}{
}
\newcommand{\modelname}{\texttt{Spatial-VCD}}
\definecolor{ForestGreen}{RGB}{34,139,34}
\definecolor{cvprblue}{RGB}{0,102,204}

\title{\emph{Smart Laziness Makes Efficient Spatial Intelligence}: \\ Exploring View Compensation for Spatial MLLMs}
\author{
    Zhenyu Lu\textsuperscript{\rm 1,2,5},
    Liupeng Li\textsuperscript{\rm 3},
    Haoqian Kang\textsuperscript{\rm 3},
    Ying Luo\textsuperscript{\rm 4}, \\
    Chengkai Zhuang\textsuperscript{\rm 3}, 
    Ke Chen\textsuperscript{\rm 2},
    Jinpeng Wang\textsuperscript{\rm 3}\corresponding}
\affiliations{
    \textsuperscript{\rm 1}Shenzhen Institutes of Advanced Technology, Chinese Academy of Sciences\\
    \textsuperscript{\rm 2}Pengcheng Laboratory\\
    \textsuperscript{\rm 3}Harbin Institute of Technology, Shenzhen\\
    \textsuperscript{\rm 4}Meituan, Beijing\\
    \textsuperscript{\rm 5}University of Chinese Academy of Sciences\\
    zhenyulu22@m.fudan.edu.cn, wangjp26@gmail.com
}

\usepackage{bibentry}

\begin{document}

\maketitle
\begin{abstract}
Recent multimodal large language models (MLLMs) can acquire spatial cues from ordinary RGB videos, but effective spatial understanding requires sufficient evidence across viewpoints.
Existing methods either rely on external 3D or 2.5D inputs or sample only a limited number of complete RGB frames under the MLLM visual-token budget, omitting intermediate observations that may reveal new objects, surfaces, and geometric relations.
We propose \textbf{\modelname{}}, a visual-token-efficient framework that introduces \textbf{V}iew-\textbf{C}ompensated \textbf{D}elta for denser video observation.
\modelname{} applies full 2D visual encoding only to uniformly sampled keyframes and represents intermediate-frame geometry with compact delta tokens.
It predicts structured affine parameters from adjacent-frame pose representations, conditions reference geometry tokens, and retains high-scoring target tokens with one residual token.
The resulting keyframe and delta representations reduce the visual context passed to the MLLM while incorporating more observations.
Across standard 3D spatial benchmarks, 
\modelname{} achieves the highest reported VSI-Bench average and strong or leading results across the remaining benchmarks.
End-to-end profiling shows fewer visual tokens, lower latency, and higher scene throughput than 16-frame sampling baselines.
Matched SFT and GRPO comparisons indicate a contribution from delta modeling beyond reinforcement learning, while component analyses support view compensation and score-based delta selection.
Code is at \url{https://github.com/ZhenyuLU-Heliodore/Spatial-VCD}. 
\end{abstract}
\section{Introduction}
\label{sec: introduction}
Spatial intelligence~\citep{vsi-bench_2025, spatial_reasoning_survey_2025} is a fundamental capability for understanding the physical world.
Recent multimodal large language models (MLLMs)~\citep{GPT-4o_2024, Qwen2.5VL_2025} can acquire spatial cues from ordinary RGB videos.
However, processing scene videos remains constrained by the visual-token budget of the MLLM~\citep{RLT_2024}.
Because each complete frame contributes many visual tokens, existing methods typically encode only a sparse subset of the available observations~\citep{VG-LLM_2025}, reducing the visual and spatial evidence available~\citep{CVSearch_2026} during training and inference. \par

Existing efforts to equip MLLMs with spatial intelligence can be broadly grouped into two categories.
\textbf{3D-Input Methods}~\citep{3D-LLaVA_2025, Video-3D-LLM_2025, LL3DA_2024} rely on external 3D or 2.5D information, such as point clouds or depth maps, limiting their applicability when such inputs are unavailable.
\textbf{Frame-Sampling Based Methods}~\citep{Spatial-MLLM_2025, 3DRS_2025, 3DThinker_2025} avoid this dependency by sampling RGB frames and encoding them with visual and geometry-aware modules.
Under a fixed visual-token budget, however, they retain only a limited number of complete frames and omit intermediate observations~\citep{VG-LLM_2025}.
This can lose useful spatial evidence in moving-camera videos, where new objects, surfaces, and geometric relations may be progressively revealed across adjacent views~\citep{Objectrelator_2025}.
Consequently, \textit{how to preserve informative spatial changes under a limited visual-token budget} remains a central challenge. \par

\begin{figure*}[t]
    \centering
    \begin{minipage}[t]{0.48\textwidth}
        \centering
        \includegraphics[width=\linewidth]{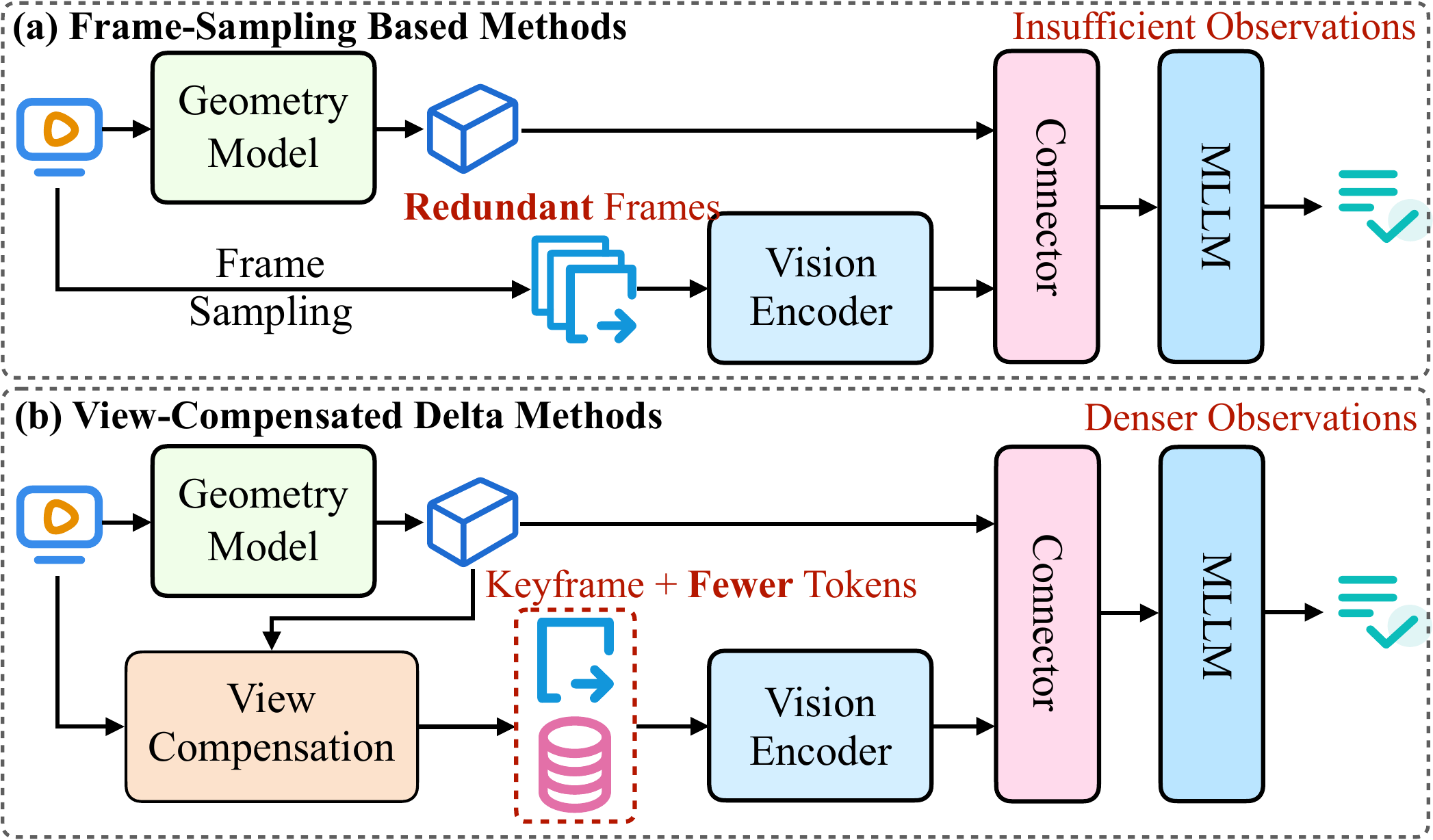}
\caption{\textbf{Frame sampling vs. Spatial-VCD modeling.}
Frame-sampling based methods retain sparse complete frames under a limited token budget, limiting observations.
\textbf{\modelname{}} instead keeps keyframes and represents intermediate frames with compact view-compensated delta tokens, enabling denser observations with fewer tokens passed to the MLLM.}
\label{fig:teaser_comparison}
    \end{minipage}
    \hfill
    \begin{minipage}[t]{0.48\textwidth}
        \centering
        \includegraphics[width=\linewidth]{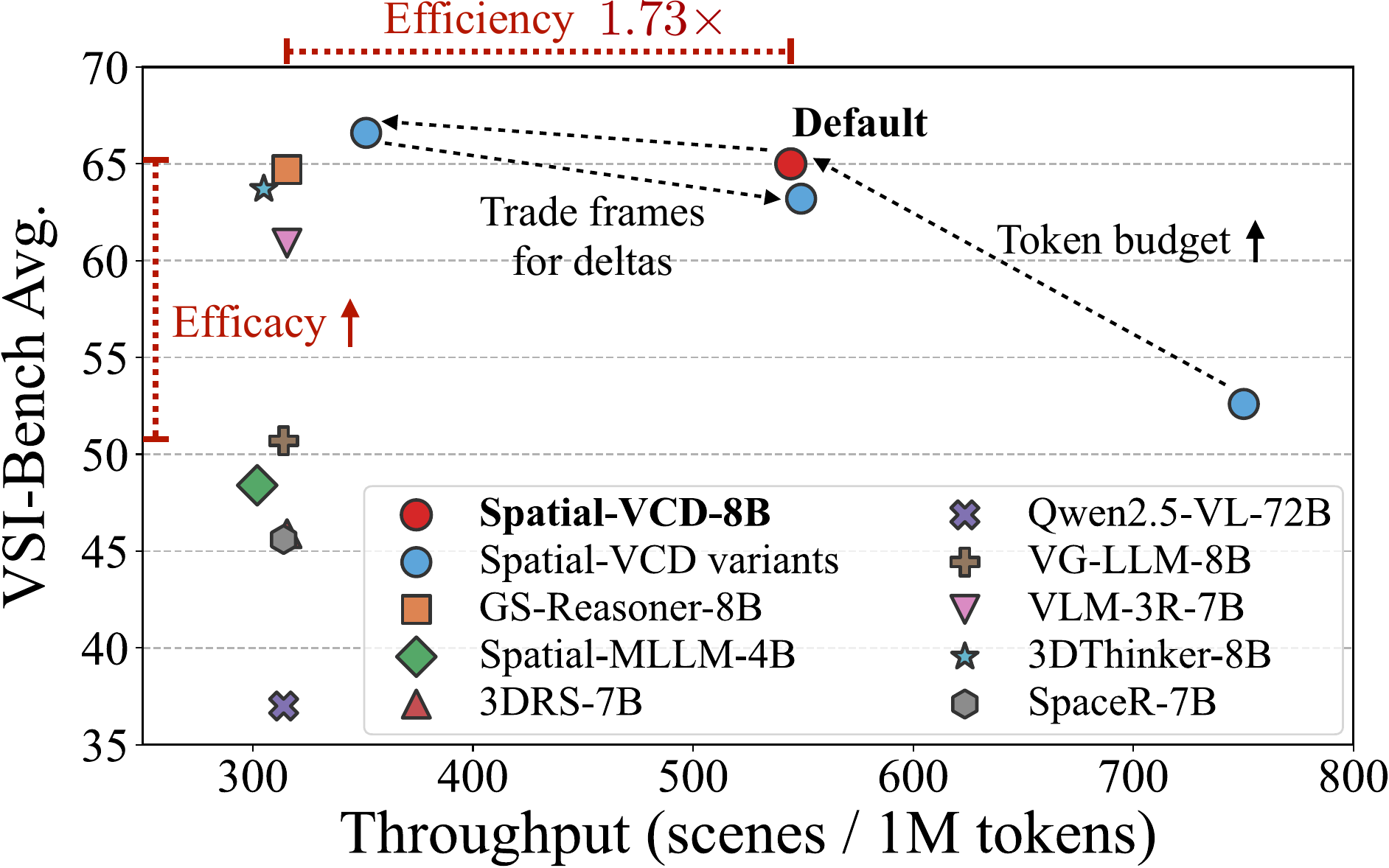}
\caption{\textbf{Performance--token-budget tradeoff on VSI-Bench.}
\modelname{} achieves higher accuracy with better visual-token throughput than frame-sampling baselines.
Blue points denote variants with different numbers of intermediate frames \(S_{\Delta}\) and selected delta tokens \(K\), illustrating the tradeoff between performance and visual-token cost.}
        \label{fig:tradeoff_vsi}
    \end{minipage}
\end{figure*}

To address this challenge, we propose \textbf{\modelname{}}, a visual-token-efficient framework that introduces \textbf{V}iew-\textbf{C}ompensated \textbf{D}elta to retain denser video observations, as illustrated in \Cref{fig:teaser_comparison}.
Rather than discarding intermediate frames, \modelname{} represents their view-compensated changes with compact delta tokens.
This design targets moving-camera videos, where naive frame differences~\citep{RLT_2024} can be dominated by viewpoint changes rather than task-relevant scene updates.
Specifically, \modelname{} predicts affine parameters~\citep{ASIFT_2009} from adjacent-frame pose representations and uses them to condition reference geometry tokens before scoring target patches.
The selected geometry tokens and one residual token form each intermediate-frame delta observation, while full visual and geometry tokens are retained for keyframes.
This enables denser observations while limiting the visual context passed to the MLLM. \par

Across the evaluated spatial benchmarks, \modelname{} achieves the highest reported average on VSI-Bench~\citep{vsi-bench_2025}, strong or leading results on ScanQA~\citep{ScanQA_2022} and SQA3D~\citep{sqa3d_2022}, and leading performance on several Scan2Cap~\citep{Scan2Cap_2021} metrics.
End-to-end profiling under the ScanNet setting shows that \modelname{} reduces visual-token count and latency while improving scene throughput over 16-frame sampling baselines.
The tradeoff analyses further characterize how \(S_{\Delta}\) and \(K\) balance performance and visual-token cost.
Under matched backbones, training data, optimization, and comparable visual-token budgets, \modelname{} outperforms uniform sampling after both SFT and GRPO, supporting a contribution from delta modeling beyond reinforcement learning~\citep{grpo_2024, Spatial-MLLM_2025, CoPRS_2026}.
Component ablations further support the roles of view compensation and score-based delta selection.
Qualitative visualizations show that selected delta tokens often concentrate on newly visible regions across intermediate frames.

To summarize, we make the following contributions:
\setlist{nolistsep}
\begin{itemize}

\item \textbf{Dense Observation under Token Budget.}
We introduce \modelname{}, which retains keyframes as full observations and compresses intermediate-frame geometry into selected delta tokens and one residual token.
This enables denser video observations while applying full 2D visual encoding only to keyframes and limiting the visual context passed to the MLLM.

\item \textbf{View-Compensated Delta Modeling.}
We propose View-Compensated Delta for moving-camera videos, where adjacent-frame changes can be dominated by viewpoint shifts.
Using adjacent-frame pose representations, \modelname{} predicts structured affine parameters to condition reference geometry tokens before scoring and selecting target patches.

\item \textbf{Performance, Efficiency, and Analyses.}
\modelname{} achieves strong or leading results across four benchmarks.
End-to-end profiling under the ScanNet setting shows fewer visual tokens, lower latency, and higher scene throughput than 16-frame sampling baselines.
Matched training-stage comparisons and component ablations further support the contributions of delta modeling, view compensation, and score-based selection.

\end{itemize}

\begin{figure*}[t]
    \centering
    \includegraphics[width=\textwidth]{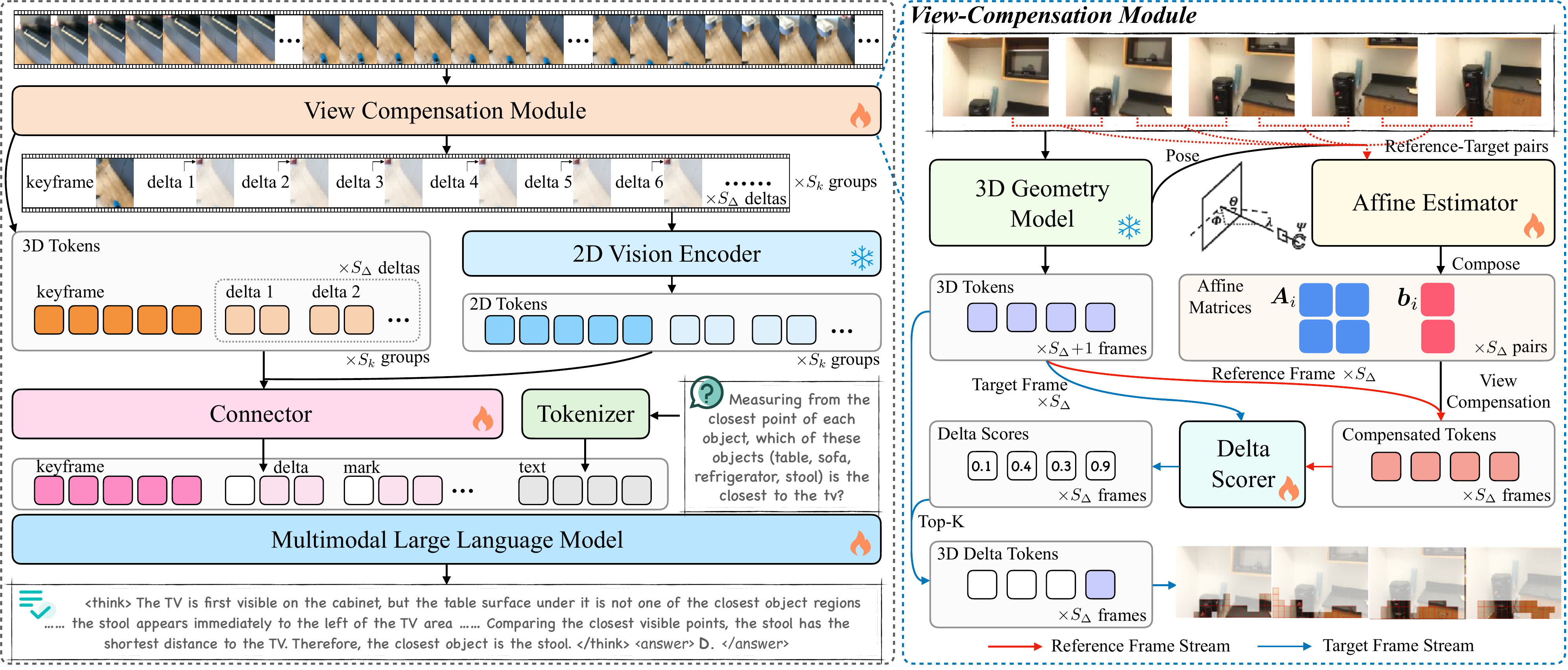}

\caption{
\textbf{Overall architecture.}
\modelname{} groups video frames into keyframes and intermediate frames, fuses keyframe geometry and visual tokens, and converts intermediate geometry into compact delta tokens for MLLM reasoning under a limited visual token budget.
The right panel details view compensation, which estimates adjacent affine relations, compensates reference geometry tokens, scores target patches, and retains top-\(K\) tokens with one residual token.
}
    \label{fig:arch}

\end{figure*}

\section{Related Work}
\label{sec:related_work}

\subsubsection{Spatial Intelligence with MLLMs.}
MLLM spatial intelligence research uses explicit 3D inputs or RGB videos. 3D-LLM~\citep{3D-LLM_2023} and 3D-LLaVA~\citep{3D-LLaVA_2025} use point clouds, depth maps, or other non-RGB 3D/2.5D signals. Recent methods extract spatial cues from RGB frames. BAGEL~\citep{BAGEL_2025} uses large-scale multimodal training, while VG-LLM~\citep{VG-LLM_2025} and Video-3D LLM~\citep{Video-3D-LLM_2025} incorporate estimated or implicit geometry into video representations. 
Recent work improves spatial reasoning through reconstruction, pretext tasks, distillation, or reinforcement learning~\citep{3DThinker_2025, Ross3d_2025, AffIn-Space_2026, SpaceR_2026}. However, most RGB-video methods process sampled full frames, limiting observations under fixed token budgets. \modelname{} combines full keyframes with view-compensated delta tokens for intermediate frames, enabling denser observations without ground-truth 3D inputs.

\subsubsection{Efficient Video Representation.}
Classical video coding exploits temporal redundancy through prediction and residual coding, as in H.264/AVC~\citep{H264_2003}, but targets pixel reconstruction and bit-rate reduction. Recent transformer methods instead reduce token redundancy. Run-Length Tokenization~\citep{RLT_2024} removes repeated patches across frames, while token-merging methods group or align redundant tokens for video understanding and editing~\citep{video-token-mergin_2024,vidtome_2024}. Unlike these methods, \modelname{} targets moving-camera videos, where viewpoint changes affect most patches, and uses adjacent-view geometry to select informative tokens under a limited visual token budget.
\subsection{Overview of Spatial-VCD}

\subsubsection{Overall.}
Given an \(S\)-frame video \(\bm{V}=\{\bm{I}_s\}_{s=1}^{S}\) and question \(Q\), \modelname{} (\Cref{fig:arch}) aims to preserve more spatial information under a limited token budget.
We partition \(\bm{V}\) into \(S_k\) groups \(\{\mathcal{G}_i\}_{i=1}^{S_k}\), where
\(\mathcal{G}_i=\{\bm{I}_{i,0},\bm{I}_{i,1},\ldots,\bm{I}_{i,S_{\Delta}}\}\).
\(\bm{I}_{i,0}\) is a uniformly sampled keyframe, and \(\{\bm{I}_{i,j}\}_{j=1}^{S_{\Delta}}\) are intermediate frames for constructing delta tokens.
The 3D geometry model encodes all frames into geometry tokens \(\bm{g}_{i,j}\) and pose representations \(\bm{p}_{i,j}\), while the 2D vision encoder encodes only keyframes into visual tokens \(\bm{v}_{i,0}\).
Keyframes retain full geometry and visual tokens \((\bm{g}_{i,0},\bm{v}_{i,0})\).
For each intermediate frame, the view compensation module selects geometry tokens with high delta scores and aggregates remaining patches into one residual token, forming compact delta tokens \(\bm{g}^{\Delta}_{i,j}\).
A connector fuses keyframe geometry and visual tokens and maps geometry-only delta tokens to MLLM embeddings.
These tokens enter the MLLM alongside text tokens for autoregressive decoding.

\subsubsection{Dual-Path Encoding.}
\modelname{} uses a dual-path encoder with a 2D vision encoder~\citep{Qwen2.5VL_2025} \(\mathcal{E}_{\text{2d}}\) and a 3D geometry model~\citep{VGGT_2025} \(\mathcal{E}_{\text{3d}}\).
For each keyframe \(\bm{I}_{i,0}\), the 2D branch extracts visual tokens
\(\bm{v}_{i,0}=\mathcal{E}_{\text{2d}}(\bm{I}_{i,0})\), providing appearance and semantic information.
The 3D branch processes all keyframes and intermediate frames to extract geometry tokens and pose representations:
{%
     
  \begin{equation}
    \begin{gathered}
\{(\bm{g}_{i,j}, \, \bm{p}_{i,j})\}_{i,j}
=
\mathcal{E}_{\text{3d}}( \{\mathcal{G}_i\}_{i=1}^{S_k}).
    \end{gathered}
  \end{equation}
} \noindent
The keyframe geometry tokens \(\bm{g}_{i,0}\) complement the visual tokens for spatial representation.
The intermediate-frame geometry tokens \(\bm{g}_{i,j}\) are used for delta construction, while the pose representations \(\bm{p}_{i,j}\) estimate adjacent view changes in the view compensation module.

\subsubsection{Delta Token Construction and Decoding.}
For each group \(\mathcal{G}_i\), the view compensation module constructs delta tokens from adjacent frame pairs, as specified later.
Given a reference frame \(\bm{I}_{i,j-1}\) and a target frame \(\bm{I}_{i,j}\), it predicts affine parameters from their pose representations and uses them to compensate the reference geometry tokens.
The compensated reference tokens are compared with the target geometry tokens to score target patches according to their view-compensated changes.
The top-\(K\) target geometry tokens are retained as selected delta tokens, while the remaining patches are mean-pooled into one residual token.
Together, they form \(\bm{g}^{\Delta}_{i,j}\), while the keyframe retains full tokens \((\bm{g}_{i,0},\bm{v}_{i,0})\).
A connector following~\citet{Spatial-MLLM_2025} fuses the keyframe geometry and visual tokens into \(\bm{e}_{i,0}\), and maps each geometry-only delta observation into \(\bm{e}^{\Delta}_{i,j}\).
Before the delta tokens of each intermediate frame, we insert a mark token \(\bm{m}_{\Delta}\) to indicate that the following tokens represent a view-compensated delta observation.
The final visual token sequence is
{%
     
  \begin{equation}
    \begin{gathered}
\bm{T}_{\text{vis}}
=
\left[
\left\{
\bm{e}_{i,0},
\left\{
\bm{m}_{\Delta},\bm{e}^{\Delta}_{i,j}
\right\}_{j=1}^{S_{\Delta}}
\right\}_{i=1}^{S_k}
\right].
    \end{gathered}
  \end{equation}
} \noindent
The visual sequence is fed into the MLLM with \(\bm{T}_{\text{text}}\).

\subsection{View-Compensated Delta}
\label{subsec:view_compensation}

\subsubsection{Reference Target Pairing.}
As in \Cref{fig:arch}, the view compensation module operates on adjacent frame pairs within each group \(\mathcal{G}_i\).
For the \(j\)-th intermediate frame, \(\bm{I}_{i,j-1}\) and \(\bm{I}_{i,j}\) are the reference and target frames, where \(j=1,\ldots,S_{\Delta}\).
The goal is to retain target patches providing spatial information beyond the reference observation.
Since adjacent-frame differences in moving-camera videos can be dominated by viewpoint changes, we first compensate the reference geometry tokens using the estimated adjacent-view relation.

\subsubsection{Affine Estimation.}
For each reference-target pair \((\bm{I}_{i,j-1},\bm{I}_{i,j})\), we estimate an affine transform from their pose representations \((\bm{p}_{i,j-1},\bm{p}_{i,j})\).
Rather than directly using pose representations for scoring, we convert their relation into a compact transform aligned with the patch grid.
We adopt a decomposed affine parameterization~\citep{ASIFT_2009} and use lightweight MLP heads to predict two rotations, one tilt, one scale, and a translation \(\bm{b}_{i,j}\).
The rotations are predicted as normalized \((\cos,\sin)\) vectors, while tilt and scale are constrained by log-space \(\tanh\) parameterization.
The estimator is initialized as identity by setting rotations to \((1,0)\), tilt and scale to one, and translation to zero.
The affine parameters are composed as
{%
     
  \begin{equation}
    \begin{gathered}
\bm{A}_{i,j}
=
\lambda_{i,j}\bm{R}(\psi_{i,j})\bm{T}(t_{i,j})\bm{R}(\phi_{i,j}),
    \end{gathered}
    \label{eq:vcd_affine_decomp}
  \end{equation}
} \noindent
where \(\lambda_{i,j}\) is the scale, \(t_{i,j}\) is the tilt, \(\phi_{i,j},\psi_{i,j}\) are the two rotations, \(\bm{T}(t)\) denotes a tilt transform with factor \(t\), \(\bm{R}(\theta)\) denotes a 2D rotation by angle \(\theta\), and the translation is \(\bm{b}_{i,j}\).

\subsubsection{Compensated Delta Scoring.}
After estimating \((\bm{A}_{i,j},\bm{b}_{i,j})\), we score target patches according to their changes after view compensation.
The affine parameters first condition the reference geometry tokens:
{%
     
  \begin{equation}
    \begin{gathered}
\tilde{\bm{g}}_{i,j-1}
=
f_{\text{comp}}\!\left(\bm{g}_{i,j-1},\bm{A}_{i,j},\bm{b}_{i,j}\right),
    \end{gathered}
  \end{equation}
} \noindent
where \(f_{\text{comp}}\) is an MLP for representation-level view compensation.
We then compare the compensated reference tokens with the target geometry tokens to obtain delta scores:
{%
     
  \begin{equation}
    \begin{gathered}
\bm{s}_{i,j}
=
\sigma\!\left(
f_{\text{score}}\!\left(
\bm{g}_{i,j},
\tilde{\bm{g}}_{i,j-1}
\right)
\right),
    \end{gathered}
    \label{eq:delta_score}
  \end{equation}
} \noindent
where \(f_{\text{score}}\) is an MLP and \(\bm{s}_{i,j}\in[0,1]^N\) contains patch-wise scores for the \(N\) target tokens.
Because the affine parameters directly condition the reference tokens, their predictions affect the subsequent delta scoring rather than serving as optional side information.
We regularize the scores toward near-binary decisions with a target active ratio, as introduced below.

\subsubsection{Delta Token Selection.}
Given \(\bm{s}_{i,j}\), we retain the top \(K\) target geometry tokens and multiply them by their corresponding scores.
The retained tokens emphasize patches with high view-compensated delta scores.
The remaining geometry tokens are mean-pooled into one residual token to preserve coarse information outside the top-\(K\) selection.
Together, the \(K\) selected tokens and one residual token form the compact delta observation \(\bm{g}^{\Delta}_{i,j}\) for each intermediate frame.

\begin{table}[t]
\centering
\setlength{\tabcolsep}{2pt}
\caption{\textbf{Comparison on ScanQA and SQA3D.} \modelname{}-8B achieves the best EM on both benchmarks among video-input methods.}
\label{tab:scanqa_sqa3d}
\centering
\resizebox{\linewidth}{!}{%
\begin{tabular}{
l 
>{\hspace{2\tabcolsep}}c<{\hspace{1.5\tabcolsep}}
cccc c
}
\toprule
\multirow{2}{*}{\textbf{Methods}} &
\multicolumn{5}{c}{\textbf{ScanQA}} &
\multicolumn{1}{c}{\textbf{SQA3D}} \\
\cmidrule(lr){2-6} \cmidrule(lr){7-7}
& B-4 & Rouge & CIDEr & Meteor & EM & EM \\
\midrule

\rowcolor{gray!10}
\multicolumn{7}{l}{\textit{3D/2.5D-Input Methods}}\\
3D-LLM (\citeyear{3D-LLM_2023})             & 12.0 & 35.7 & 69.4  & 14.5 & 20.5 & --   \\
LL3DA (\citeyear{LL3DA_2024})               & 13.5 & 37.3 & 76.8  & 15.9 & --   & --   \\
Chat-Scene (\citeyear{Chat-Scene_2024})     & 14.3 & 41.6 & 87.7  & 18.0 & 21.6 & 54.6 \\
3D-LLaVA (\citeyear{3D-LLaVA_2025})         & 17.1 & 43.1 & 92.6  & 18.4 & --   & 54.5 \\
Video-3D LLM (\citeyear{Video-3D-LLM_2025}) & 16.2 & 49.0 & 102.1 & 19.8 & --   & 58.6 \\
Ross3D-7B (\citeyear{Ross3d_2025})           & 17.9 & 50.7 & 107.0 & 20.9 & 30.8 & 63.0 \\
\midrule

\rowcolor{gray!10}
\multicolumn{7}{l}{\textit{Frame-Sampling Based Methods}}\\
Qwen2.5-VL-72B (\citeyear{Qwen2.5VL_2025})      & 12.0 & 35.2 & 66.9 & 13.0 & --   & 47.0 \\
LLaVA-Video-7B (\citeyear{LLaVA-Video_2025})    & 3.1  & 44.6 & 88.7 & 17.7 & --   & 48.5 \\
BAGEL-7B-FT (\citeyear{BAGEL_2025})             & 14.7 & \emph{46.3} & 95.5 & \emph{18.7} & 27.0 & 57.2 \\
SPAR-7B (\citeyear{SPAR_2025})                  & \emph{15.3} & --   & 90.7 & --   & --   & \emph{58.1} \\
Oryx-34B (\citeyear{Oryx_2024})                 & --   & 37.3 & 72.3 & 15.0 & --   & --   \\
Spatial-MLLM-4B (\citeyear{Spatial-MLLM_2025})  & 14.8 & 45.0 & 91.8 & 18.4 & --   & 55.9 \\
3DRS-7B (\citeyear{3DRS_2025})                  & -- & -- & \textbf{104.8} & -- & \underline{30.3} & \textbf{60.6} \\
GS-Reasoner-8B (\citeyear{GS-Reasoner_2026})    & \underline{16.2} & \underline{49.2} & \underline{102.6} & \underline{19.8} & 29.9 & \underline{59.9} \\

\rowcolor{gray!10}
\multicolumn{7}{l}{\textit{View Compensation Methods}}\\
\rowcolor{gray!20}
\modelname{}-4B & 15.0 & 46.1 & 95.6 & \emph{18.7} & \emph{30.0} & 57.4 \\
\rowcolor{gray!20}
\modelname{}-8B & \textbf{16.7} & \textbf{50.5} & \emph{102.4} & \textbf{20.5} & \textbf{31.2} & \textbf{60.6} \\
\bottomrule
\end{tabular}%
}

\end{table}

\subsection{Learning Objectives}
\label{subsec:learning_obj}

\subsubsection{Delta Score Regularization.}
The view compensation module predicts patch-wise scores \(\bm{s}_{i,j}\in[0,1]^N\) for each intermediate frame \(\bm{I}_{i,j}\), where \(N\) denotes the number of patch tokens.
To encourage sparse and budget-aligned scores, we apply two regularization terms.
First, we encourage the scores to approach binary decisions:
{%
     
  \begin{equation}
    \begin{gathered}
\mathcal{L}_{\text{bin}}
=
\mathbb{E}_{i,j,n}
\left[
s_{i,j}^{(n)}
\left(1-s_{i,j}^{(n)}\right)
\right].
    \end{gathered}
  \end{equation}
} \noindent
Second, we constrain the average active ratio to match the target ratio \(\rho\), which is determined by the delta token budget:
{%
     
  \begin{equation}
    \begin{gathered}
\mathcal{L}_{\text{ratio}}
=
\left(
\mathbb{E}_{i,j,n}
\left[
s_{i,j}^{(n)}
\right]
-
\rho
\right)^2 .
    \end{gathered}
  \end{equation}
} \noindent
The residual token is constructed after top-\(K\) selection and is not included in the active-ratio regularization.
The overall score regularization is
{%
     
  \begin{equation}
    \begin{gathered}
\mathcal{L}_{\text{score}}
=
\mathcal{L}_{\text{bin}}
+
\alpha\,\mathcal{L}_{\text{ratio}} .
    \end{gathered}
  \end{equation}
} \noindent
where \(\alpha\) balances the binary and the active ratio constraint.

\begin{table*}[t]
\setlength{\tabcolsep}{2pt}
\caption{\textbf{Comparison on VSI-Bench.} \modelname{} achieves the best average performance among all compared methods.}
\label{tab:vsi}
\makebox[\textwidth][c]{%
\resizebox{\textwidth}{!}{%
\begin{tabular}{
l >{\hspace{7\tabcolsep}}
c<{\hspace{4\tabcolsep}}
c
>{\hspace{4\tabcolsep}}c<{\hspace{4\tabcolsep}}
cccc cccc
}
\toprule
\multirow{2}{*}{\textbf{Methods}} &
\multirow{2}{*}{\textbf{Year}} &
\multirow{2}{*}{\textbf{Rank}} &
\multirow{2}{*}{\textbf{Average}} &
\multicolumn{4}{c}{\textbf{Numerical Question}} &
\multicolumn{4}{c}{\textbf{Multiple-Choice Question}} \\
\cmidrule(lr){5-8} \cmidrule(lr){9-12}
& & & &
Obj. Cnt. & Abs. Dist. & Obj. Size & Room Size &
Rel. Dist. & Rel. Dir. & Route Plan & Appr. Order
\\
\midrule

\rowcolor{gray!10}
\multicolumn{12}{l}{\textit{Proprietary Models (API)}}\\
GPT-4o            & \citeyear{GPT-4o_2024} & 4  & 34.0 & 46.2 & 5.3  & 43.8 & 38.2 & 37.0 & 41.3 & 31.5 & 28.5 \\
Gemini-1.5-Flash  & \citeyear{Gemini-1.5_2024} & 3  & 42.1 & 49.8 & 30.8 & 53.5 & 54.4 & 37.7 & 41.0 & 31.5 & 37.8 \\
Gemini-1.5 Pro    & \citeyear{Gemini-1.5_2024} & 1  & 45.4 & 56.2 & 30.9 & 64.1 & 43.6 & \emph{51.3} & 46.3 & 36.0 & 34.6 \\
Gemini-2.0 Flash  & 2025 & 1 & 45.4 & --   & --   & --   & --   & --   & --   & --   & --   \\
\midrule

\rowcolor{gray!10}
\multicolumn{12}{l}{\textit{Open-Source Models}}\\
InternVL2-2B         & \citeyear{InternVL2.5_2024} & 6 & 27.4 & 21.8 & 24.9 & 22.0 & 35.0 & 33.8 & 44.2 & 30.5 & 7.1  \\
InternVL2-40B        & \citeyear{InternVL2.5_2024} & 5 & 36.0 & 34.9 & 26.9 & 46.5 & 31.8 & 42.1 & 32.2 & 34.0 & 39.6 \\
LongVILA-8B          & \citeyear{LongVILA_2025} & 7 & 21.6 & 29.1 & 9.1  & 16.7 & 0.0  & 29.6 & 30.7 & 32.5 & 25.5 \\
LLaVA-OneVision-72B  & \citeyear{LLaVA-OneVision_2025} & 3 & 40.2 & 43.5 & 23.9 & 57.6 & 37.5 & 42.5 & 39.9 & 32.5 & 44.6 \\
LLaVA-Video-72B      & \citeyear{LLaVA-Video_2025} & 2 & 40.9 & 48.9 & 22.8 & 57.4 & 35.3 & 42.4 & 36.7 & 35.0 & 48.6 \\
Qwen2.5VL-72B        & \citeyear{Qwen2.5VL_2025} & 4 & 37.0 & 25.1 & 29.3 & 54.5 & 38.8 & 38.2 & 37.0 & 34.0 & 28.9 \\
BAGEL-7B-FT          & \citeyear{BAGEL_2025} & 1 & 46.3 & 62.8 & 36.3 & 56.4 & 49.7 & 46.1 & 49.4 & 26.8 & 43.1 \\
\midrule

\rowcolor{gray!10}
\multicolumn{12}{l}{\textit{Specialized Spatial Models}}\\
SAT-LLaVA-Video-7B & \citeyear{SAT-LLaVA-Video_2024} & --  & --   & --   & --   & --   & 47.3 & 41.1 & 37.1 & 36.1 & 40.4 \\
SPAR-8B            & \citeyear{SPAR_2025} & 12 & 41.1 & --   & --   & --   & --   & --   & --   & --   & --   \\
VG-LLM-4B          & \citeyear{VG-LLM_2025} & 9 & 47.3 & 66.0 & 37.8 & 55.2 & 59.2 & 44.6 & 45.6 & 33.5 & 36.4 \\
VG-LLM-8B          & \citeyear{VG-LLM_2025} & 7 & 50.7 & 67.9 & 37.7 & 58.6 & \emph{62.0} & 46.6 & 40.7 & 32.4 & \textbf{59.2} \\
Spatial-MLLM-4B    & \citeyear{Spatial-MLLM_2025} & 8 & 48.4 & 65.3 & 34.8 & 63.1 & 45.1 & 41.3 & 46.2 & 33.5 & 46.3 \\
3DRS-7B            & \citeyear{3DRS_2025} & 10 & 45.9 & 68.7 & 34.8 & 53.6 & 56.6 & 40.9 & 43.2 & 30.4 & 39.2 \\
SpaceR-7B          & \citeyear{SpaceR_2026} & 11 & 45.6 & --   & --   & --   & --   & --   & --   & --   & --   \\
VLM-3R-7B          & 2026 & 4 & 60.9 & \underline{70.2} & 49.4 & \emph{69.2} & \textbf{67.1} & \underline{65.4} & \emph{80.5} & \underline{45.4} & 40.1 \\
3DThinker-4B       & 2026 & 5 & 59.1 & --   & --   & --   & --   & --   & --   & --   & --   \\
3DThinker-8B       & 2026 & 3 & \emph{63.7} & --   & --   & --   & --   & --   & --   & --   & --   \\
GS-Reasoner-8B     & 2026 & 2 & \underline{64.7} & \emph{69.1} & \textbf{61.9} & \underline{70.0} & \underline{65.7} & \underline{65.4} & \textbf{88.9} & \emph{44.3} & \emph{52.3} \\

\rowcolor{gray!20}
\modelname{}-4B    & 2026  & 6 & 55.4 & 66.5 & \emph{51.8} & 62.7 & 58.5 & \emph{51.3} & 67.0 & 37.2 & 48.3 \\

\rowcolor{gray!20}
\modelname{}-8B   & 2026  & 1 & \textbf{65.1} & \textbf{71.2} & \underline{61.4} & \textbf{70.6} & \underline{65.7} & \textbf{67.2} & \underline{81.6} & \textbf{46.9} & \underline{56.2} \\

\bottomrule
\end{tabular}%
}}%
\end{table*}

\subsubsection{Training Objective.}
We optimize \modelname{} through supervised fine-tuning (SFT) followed by reinforcement learning.
During SFT, the model generates the target answer sequence \(\bm{o}\) conditioned on the multimodal input sequence \(\bm{T}=[\bm{T}_{\text{vis}},\bm{T}_{\text{text}}]\).
The autoregressive cross-entropy loss is
{%
     
  \begin{equation}
    \begin{gathered}
\mathcal{L}_{\textsc{ce}}
=
-\sum_{t}
\log P\!\left(
o^{(t)}
\mid
\bm{o}^{(1:t-1)},\bm{T}
\right).
    \end{gathered}
  \end{equation}
} \noindent
We train \modelname{} with the SFT objective
{%
     
  \begin{equation}
    \begin{gathered}
\mathcal{L}_{\textsc{sft}}
=
\mathcal{L}_{\textsc{ce}}
+
\lambda_s\,\mathcal{L}_{\text{score}} .
    \end{gathered}
  \end{equation}
} \noindent
where \(\lambda_s\) controls the strength of score regularization.

During reinforcement learning, we freeze the view compensation module and connector, and optimize the MLLM policy \(\pi_{\bm{\theta}}\), without its vision encoder, with a group relative objective~\citep{deepseek-r1_2025, grpo_2024}.
For a fair comparison, we follow the GRPO reward design and data construction settings of Spatial-MLLM~\citep{Spatial-MLLM_2025}, with task-specific details provided in the Appendix.
For each question, the model samples a group of responses and computes relative advantages \(\widehat{A}_{i,t}\) within the group.
Let \(r_{i,t}\) denote the token-level likelihood ratio between the current policy \(\pi_{\bm{\theta}}\) and the old policy \(\pi_{\bm{\theta}_{\text{old}}}\):
{%
     
  \begin{equation}
    \begin{gathered}
r_{i,t}
=
\frac{
\pi_{\bm{\theta}}\!\left(o_{i,t}\mid \bm{o}_{i,1:t-1},\bm{T}\right)
}{
\pi_{\bm{\theta}_{\text{old}}}\!\left(o_{i,t}\mid \bm{o}_{i,1:t-1},\bm{T}\right)
}.
    \end{gathered}
  \end{equation}
} \noindent
The clipped policy objective is
{%
     
  \begin{equation}
    \begin{gathered}
\mathcal{L}_{\pi}
=
\mathbb{E}_{i,t}
\left[
\min
\left(
r_{i,t}\widehat{A}_{i,t},
\operatorname{clip}(r_{i,t},1-\varepsilon,1+\varepsilon)\widehat{A}_{i,t}
\right)
\right].
    \end{gathered}
  \end{equation}
} \noindent
We further apply a KL penalty against the reference policy:
{%
     
  \begin{equation}
    \begin{gathered}
\mathcal{L}_{\textsc{grpo}}
=
\mathcal{L}_{\pi}
-
\beta\,
\mathbb{D}_{\textsc{kl}}
\left[
\pi_{\bm{\theta}}
\,\Vert
\,\pi_{\text{ref}}
\right],
    \end{gathered}
  \end{equation}
} \noindent
where \(\varepsilon\) is the clipping range and \(\beta\) controls the KL penalty.
Since the view compensation module is frozen during this stage, \(\mathcal{L}_{\text{score}}\) is applied only during supervised fine-tuning.

\section{Experiments}
\label{sec:experiments}

\subsection{Experimental Setup}
\label{subsec:setup}

\subsubsection{Backbones, Datasets and Metrics.}
We instantiate \modelname{} with Qwen2.5-VL-3B/7B~\citep{Qwen2.5VL_2025} as the MLLM backbones and VGGT-1B~\citep{VGGT_2025} as the 3D geometry model.
Qwen2.5-VL extracts appearance and semantic representations, while VGGT provides geometry tokens and pose representations for view compensation.
Training consists of supervised fine-tuning (SFT) followed by GRPO~\citep{grpo_2024}.
For SFT, we use 234K spatial instances from SPAR-7M~\citep{SPAR_2025} and 63K general video samples from LLaVA-Hound~\citep{LLaVA-Hound_2025}.
For GRPO, we use the downstream task training splits, freeze the view compensation module, and update only the MLLM policy.
We evaluate on VSI-Bench~\citep{vsi-bench_2025}, ScanQA~\citep{ScanQA_2022}, SQA3D~\citep{sqa3d_2022}, and Scan2Cap~\citep{Scan2Cap_2021} using only RGB video inputs without GT point clouds or depth maps.
We report the average and all numerical and multiple-choice subtasks on VSI-Bench, BLEU-4, ROUGE, CIDEr, and METEOR on ScanQA and Scan2Cap, and exact-match (EM) accuracy on ScanQA and SQA3D.

\subsubsection{Implementation Details.}
We train \modelname{} on 8 NVIDIA A100 (80GB) GPUs with a batch size of 64 using AdamW with \(\beta_1=0.9\), \(\beta_2=0.999\), weight decay \(1\times10^{-2}\), and gradient clipping with max norm 1.0.
VGGT-1B remains frozen throughout training, with the Qwen2.5-VL vision encoder remaining frozen in both stages.
During SFT, the MLLM learning rate is \(8\times10^{-6}\), with \(10\times\) and \(5\times\) rates for the view compensation module and connector.
We use a constant learning-rate schedule with a warmup ratio of 0.03, set \(\lambda_s=0.5\) and \(\alpha=1.0\) by balancing gradient magnitudes, and set the maximum sequence length to 2{,}560.
During GRPO, we freeze the view compensation module and connector, and optimize the MLLM policy, including its vision encoder, with learning rate \(2\times10^{-6}\), cosine decay, and group size 8.

Each keyframe is capped at 196 visual tokens after MLLM image preprocessing.
For each intermediate frame, non-top-\(K\) patches are mean-pooled into one residual delta token.
Residual tokens are included in all reported visual-token budgets.
Training samples frames randomly within temporal regions, while inference uses uniform temporal sampling.
For SPAR-style training and VSI-Bench inference, we use \(S_k=4\), \(S_{\Delta}=63\), and \(K=4\), forming four \(1+63\) keyframe-intermediate groups.
For the 32-frame ScanNet-based setting on ScanQA, SQA3D, and Scan2Cap, we use \(S_k=4\), \(S_{\Delta}=7\), and \(K=32\), forming four \(1+7\) groups.
We analyze the performance and token-budget tradeoffs of \(S_{\Delta}\) and \(K\) later.

\begin{table}[t]
\centering
\setlength{\tabcolsep}{7pt}
\caption{\textbf{Comparison on Scan2Cap.} \modelname{}-8B achieves the best B-4, Rouge, and Meteor scores among video-input methods.}
\label{tab:scan2cap}
\centering
\resizebox{\linewidth}{!}{%
\begin{tabular}{
l
c<{\hspace{1\tabcolsep}}
cccc
}
\toprule
\textbf{Methods} & \textbf{Year} & B-4 & Rouge & CIDEr & Meteor \\
\midrule

\rowcolor{gray!10}
\multicolumn{6}{l}{\textit{3D/2.5D-Input Methods}}\\
Scan2Cap        & \citeyear{Scan2Cap_2021}            & 23.3 & 44.8 & 39.1 & 22.0 \\
D3Net           & \citeyear{D3Net_2022}               & 30.3 & 51.7 & 46.1 & 24.4 \\
LL3DA           & \citeyear{LL3DA_2024}               & 36.8 & --   & 65.2 & --   \\
Grounded 3D-LLM & \citeyear{Grounded-3D-LLM_2024}     & 35.5 & --   & 70.6 & --   \\
Chat-Scene      & \citeyear{Chat-Scene_2024}          & 36.3 & 58.1 & 77.1 & 28.0 \\
LLaVA-3D        & \citeyear{LLaVA-3D_2024}            & 42.6 & 63.4 & 84.1 & 29.0 \\
Video-3D LLM    & \citeyear{Video-3D-LLM_2025}        & 41.3 & --   & 83.8 & --   \\
Ross3D-7B       & \citeyear{Ross3d_2025}              & 43.4 & 66.9 & 81.3 & 30.3 \\

\midrule

\rowcolor{gray!10}
\multicolumn{6}{l}{\textit{Frame-Sampling Based Methods}}\\
VG-LLM-4B       & \citeyear{VG-LLM_2025}              & 40.9 & 62.4 & 78.6 & 28.6 \\
VG-LLM-8B       & \citeyear{VG-LLM_2025}              & 41.5 & 62.6 & 80.0 & \emph{28.9} \\
3DRS-7B         & \citeyear{3DRS_2025}                & 41.6 & --   & 86.1 & --   \\
GS-Reasoner-8B  & \citeyear{GS-Reasoner_2026}         & \underline{47.6} & \underline{69.2} & \textbf{101.0} & \underline{32.1} \\

\rowcolor{gray!10}
\multicolumn{6}{l}{\textit{View Compensation Methods}}\\
\rowcolor{gray!20}
\modelname{}-4B & 2026                                & \emph{43.9} & \emph{64.1} & \emph{87.9} & 28.8 \\
\rowcolor{gray!20}
\modelname{}-8B & 2026                                & \textbf{48.5} & \textbf{69.8} & \underline{96.4} & \textbf{32.8} \\
\bottomrule
\end{tabular}%
}
\end{table}

\subsection{Overall Performance}

\subsubsection{Continuous Video Results.}
\Cref{tab:vsi} reports VSI-Bench results.
\modelname{}-8B achieves the highest reported average score of 65.1, versus 64.7 for GS-Reasoner-8B.
It achieves the best results on object counting, relative distance, and route planning, and ranks second on approach order.
Although the average-score margin is modest, peak accuracy alone does not reflect the visual-token budget required for long-video reasoning.
\modelname{} passes compact delta tokens for intermediate observations to the MLLM instead of full visual-token sequences.
This enables denser observations with a favorable performance--token-budget tradeoff, as analyzed later.
The 4B variant also remains competitive with several larger baselines, supporting the design across the two evaluated model scales.

\subsubsection{ScanNet-Based Results.}
\Cref{tab:scanqa_sqa3d} and \Cref{tab:scan2cap} report ScanNet-based results.
Unlike VSI-Bench, these benchmarks contain sampled views of static 3D scenes, providing less dense intermediate evidence for delta modeling.
Nevertheless, \modelname{} achieves consistently strong results among video-input methods.
On ScanQA, \modelname{}-8B obtains the best B-4, Rouge, Meteor, and EM among video-input methods, while remaining competitive on CIDEr.
On SQA3D, it ties the best EM among video-input methods.
On Scan2Cap, it leads all compared methods on B-4, Rouge, and Meteor, and ranks second on CIDEr among video-input methods.
These results show that \modelname{} remains effective on sampled-view benchmarks, with a clearer advantage when dense intermediate observations are available.

\begin{figure}[t]
    \centering
    \includegraphics[width=\linewidth]{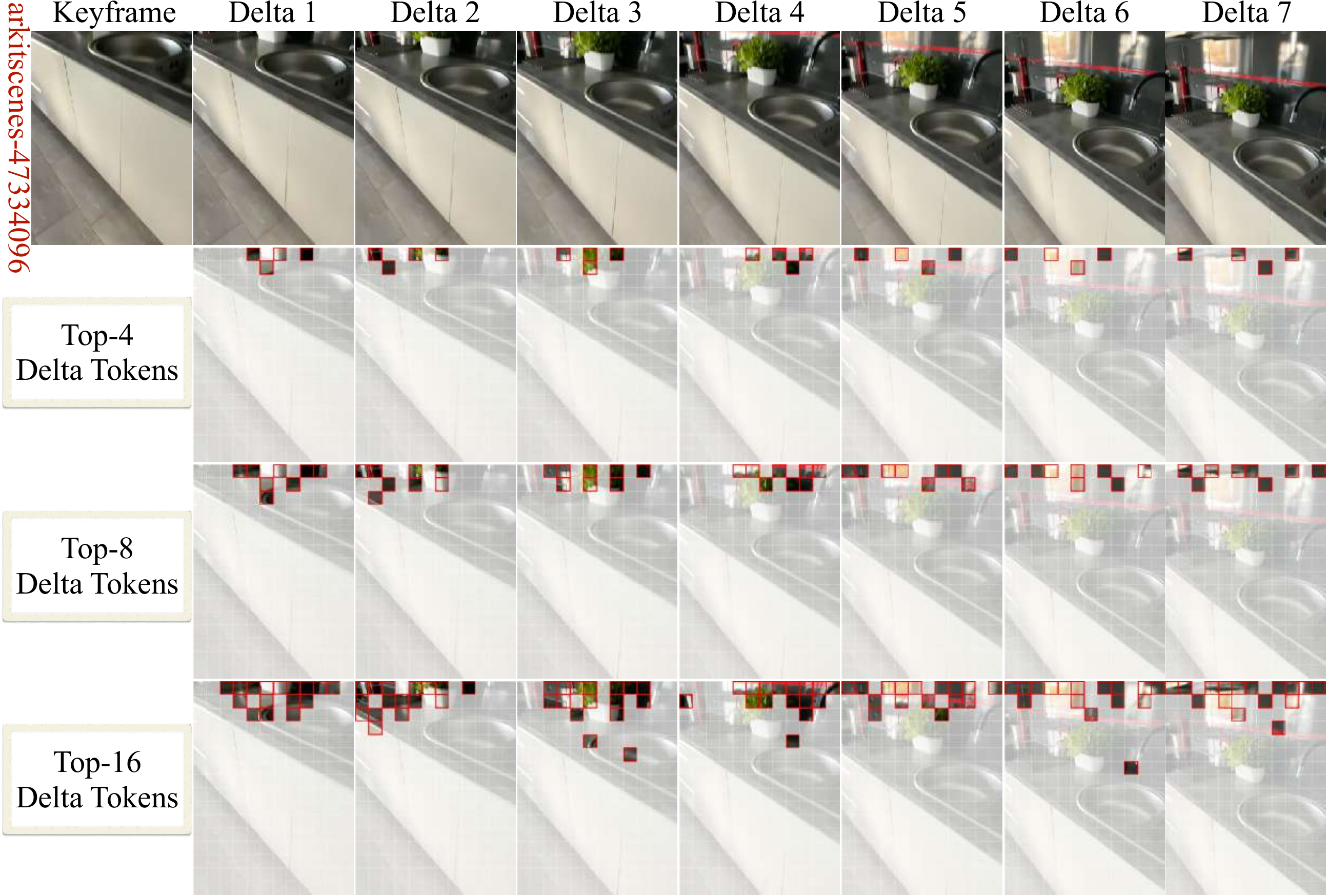}
    \caption{\textbf{Visualization of selected delta tokens.}
    Given a keyframe, \modelname{} selects patches from subsequent frames as delta tokens.
    The selected patches often concentrate on newly visible regions.
    As \(K\) increases, the retained regions become broader and include some less informative patches.}
    \label{fig:visualize_delta}
\end{figure}

\subsection{Efficiency and Delta Token Analysis}
\label{subsec:efficiency_analysis}

\subsubsection{End-to-End Efficiency.}
\begin{table}[t]
\centering
\scriptsize
\setlength{\tabcolsep}{1pt}
\caption{\textbf{Efficiency analysis under ScanNet.}
Frame-sampling methods uniformly sample 16 frames, while \modelname{} uses 4 keyframes and 28 intermediate frames.
Profiling uses 8 NVIDIA A100 (80GB) GPUs with one scene per GPU.}
\label{tab:scannet_efficiency}
\resizebox{\linewidth}{!}{%
\begin{tabular}{l c c c c}
\toprule
\multirow{2}{*}{\textbf{Methods}}
& \textbf{Observed}
& \textbf{Visual}
& \textbf{Latency}
& \textbf{Throughput} \\
& \textbf{Frames}
& \textbf{Tokens}
& \textbf{(s/scene)}
& \textbf{(scenes/s)} \\
\midrule

\multicolumn{5}{l}{\textit{Frame-Sampling Based Methods}}\\
VG-LLM-4B~\citep{VG-LLM_2025}
& 16 & 3{,}136 & 1.26 & 6.35 \\
Spatial-MLLM-4B~\citep{Spatial-MLLM_2025}
& 16 & 3{,}136 & 1.39 & 5.76 \\
\midrule

\rowcolor{gray!10}
\multicolumn{5}{l}{\textit{View Compensation Methods}}\\
\modelname{}-4B
& \(4+28\) & 1{,}708 & \textbf{0.82} & \textbf{9.76} \\
\bottomrule
\end{tabular}%
}
\end{table}

\Cref{tab:scannet_efficiency} reports end-to-end profiling under the ScanNet setting.
The frame-sampling baselines process 16 complete frames with 3{,}136 visual tokens, while \modelname{}-4B observes \(4+28\) frames with 1{,}708 visual tokens, including one residual token for each intermediate frame.
All 32 frames are processed by the frozen VGGT-1B, but only four keyframes undergo Qwen2.5-VL vision encoding.
Only the full keyframe tokens and compact delta tokens are then passed to the connector and MLLM.
Compared with VG-LLM-4B, the faster frame-sampling baseline, \modelname{} reduces the visual-token count by 45.5\%, latency by 34.9\%, and improves throughput by 53.7\%.
These measurements include vision and geometry encoding, delta construction, the connector, and MLLM inference.

\subsubsection{Token-Budget Tradeoffs.}
\begin{figure}[t]
    \centering
    \begin{subfigure}[t]{0.48\linewidth}
        \centering
        \includegraphics[width=\linewidth]{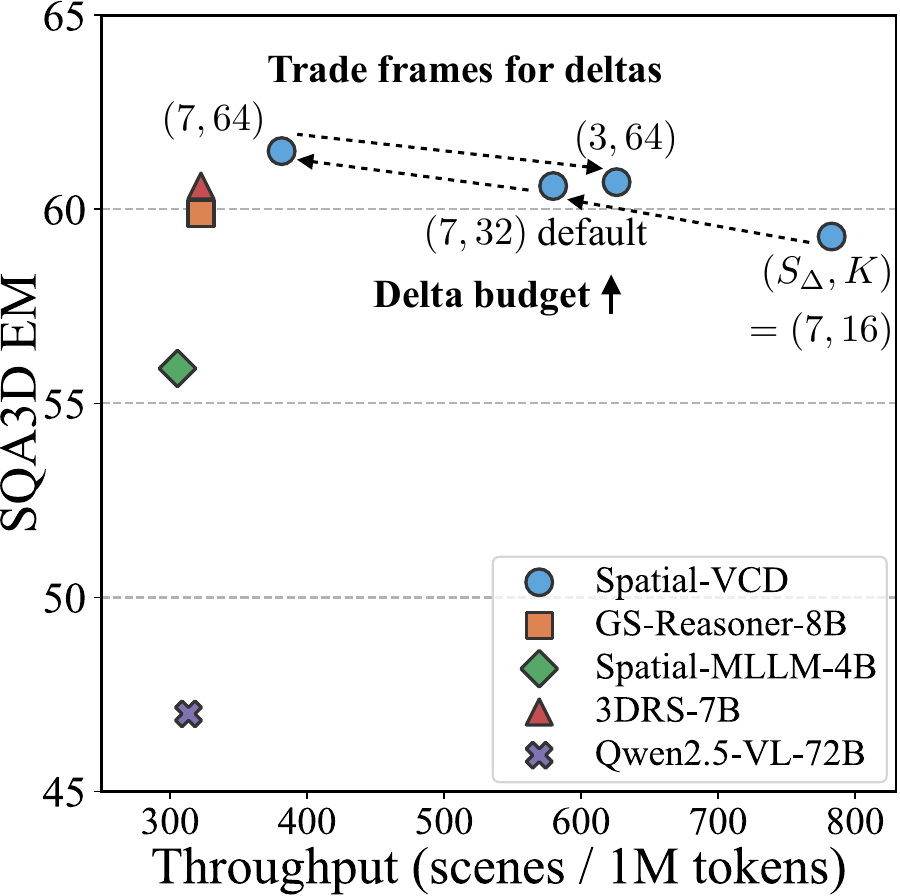}
        \caption{Tradeoff on SQA3D.}
        \label{fig:tradeoff_sqa3d}
    \end{subfigure}
    \hfill
    \begin{subfigure}[t]{0.48\linewidth}
        \centering
        \includegraphics[width=\linewidth]{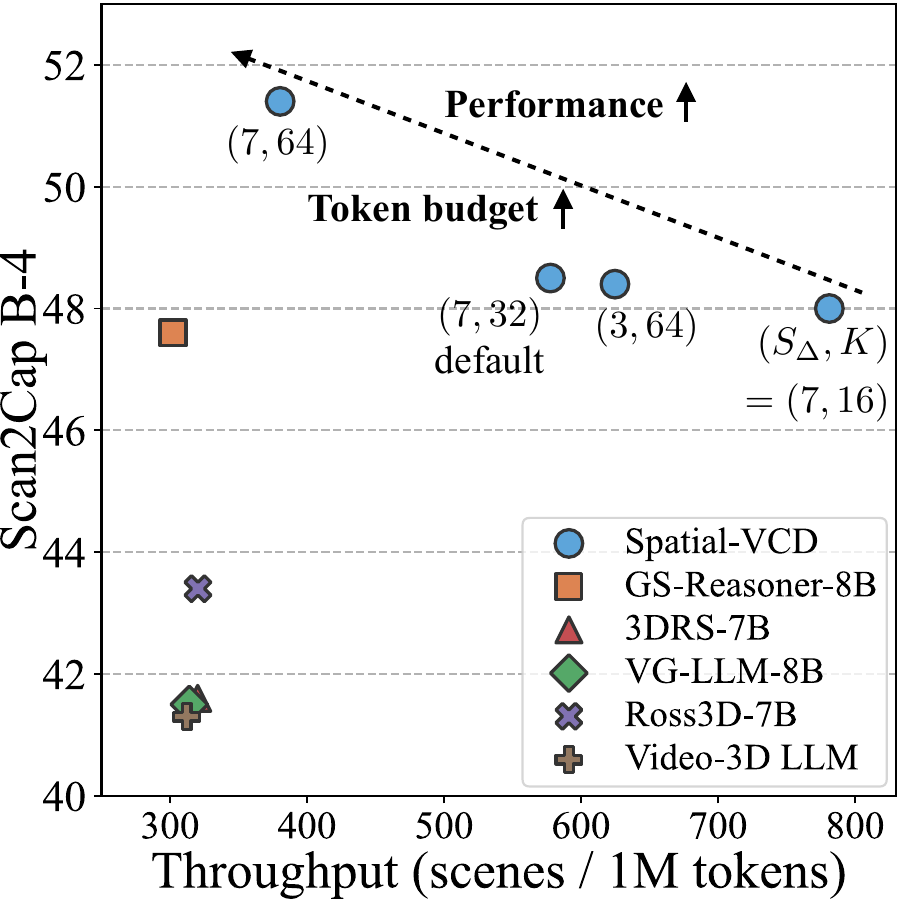}
        \caption{Tradeoff on Scan2Cap.}
        \label{fig:tradeoff_scan2cap}
    \end{subfigure}
    \caption{\textbf{Token-budget tradeoffs.}
    Performance and token-budget throughput under different \(S_{\Delta}\) and \(K\) settings.
    Visual-token counts include residual tokens.}
    \label{fig:tradeoff_analysis}
\end{figure}

We analyze how intermediate-frame count and delta budget affect performance.
For a video group, the selected-token cost of \modelname{} is approximately \(S_k(196+S_{\Delta}K)\) plus residual and special tokens.
Each keyframe retains 196 visual tokens, while each intermediate frame contributes \(K\) selected delta tokens.
Reported visual-token counts include one residual delta token per intermediate frame; mark tokens are treated as special tokens.
The VSI-Bench default uses \(4\times(196+63\times4)\) selected tokens.
Including residual tokens, it observes \(4+252\) frames with 2{,}044 visual tokens.
As shown in \Cref{fig:tradeoff_vsi}, the default setting achieves the highest reported VSI-Bench average with fewer visual tokens than 16-frame full-frame sampling.
\Cref{fig:tradeoff_sqa3d,fig:tradeoff_scan2cap} show similar tradeoffs on ScanNet-based benchmarks.
The \((7,64)\) setting achieves the strongest performance on SQA3D and Scan2Cap, while \((7,16)\) provides the highest token-budget throughput.
The default \((7,32)\) balances performance and token cost.

\subsubsection{Delta Selection Visualization.}
\Cref{fig:visualize_delta} visualizes selected delta tokens across consecutive intermediate frames.
The selected patches often concentrate on newly visible regions, including the sink, plant, and countertop, rather than covering the frame uniformly.
Increasing \(K\) retains broader spatial evidence but also introduces some less informative patches.

\subsection{Ablation Study}
\label{subsec:ablation}

\subsubsection{Delta Modeling and GRPO.}
\begin{table}[t]
\centering
\scriptsize
\setlength{\tabcolsep}{4pt}
\caption{\textbf{Delta modeling and GRPO on SQA3D.}
Both methods use matched backbones, training data, optimization, and comparable visual-token budgets.
Visual-token counts include residual tokens.}
\label{tab:training_stage_ablation}
\resizebox{\linewidth}{!}{%
\begin{tabular}{l c c cc}
\toprule
\multirow{2}{*}{\textbf{Methods}} &
\multirow{2}{*}{\shortstack{\textbf{Observed}\\\textbf{Frames}}} &
\multirow{2}{*}{\shortstack{\textbf{Visual}\\\textbf{Tokens}}} &
\multicolumn{2}{c}{\textbf{SQA3D EM}} \\
\cmidrule(lr){4-5}
& & & \textbf{SFT} & \textbf{SFT + GRPO} \\
\midrule
Uniform Sampling
& 9
& 1{,}764
& 50.6
& 53.5 \textcolor{gray}{(\(\uparrow 2.9\))} \\

\modelname{}-4B
& \(4+28\)
& 1{,}708
& \textbf{54.2}
& \textbf{57.4} \textcolor{gray}{(\(\uparrow 3.2\))} \\
\bottomrule
\end{tabular}%
}
\end{table}

\Cref{tab:training_stage_ablation} compares \modelname{} with Uniform Sampling under matched backbones, training data, optimization, and comparable visual-token budgets.
After SFT, \modelname{}-4B improves SQA3D EM from 50.6 to 54.2, yielding a 3.6-point gain.
After GRPO, the improvement remains at 3.9 points, from 53.5 to 57.4.
GRPO further improves Uniform Sampling and \modelname{} by 2.9 and 3.2 points, respectively.
The consistent gap before and after GRPO indicates that delta modeling and RL provide complementary gains.

\subsubsection{View Compensation.}
\Cref{fig:ablate_view_compensation} compares the default model with identity affine and direct pose conditioning.
The identity variant removes the learned motion-conditioned transform and causes the largest drop on both VSI-Bench and SQA3D, supporting the role of view compensation.
Direct pose conditioning recovers substantial performance but remains below the default model.
This result supports the structured affine interface beyond merely providing pose cues, without claiming that each affine component is independently necessary.

\subsubsection{Delta Token Selection.}
\begin{figure}[t]
    \centering
    \begin{subfigure}[t]{0.48\linewidth}
        \centering
        \includegraphics[width=\linewidth]{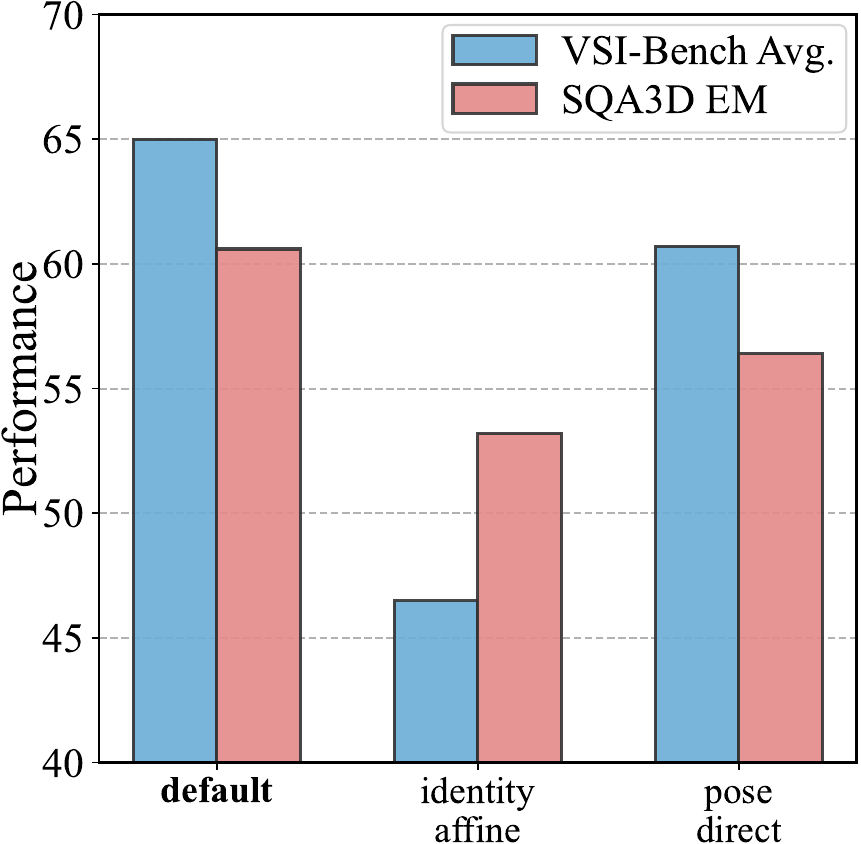}
        \caption{View compensation.}
        \label{fig:ablate_view_compensation}
    \end{subfigure}
    \hfill
    \begin{subfigure}[t]{0.48\linewidth}
        \centering
        \includegraphics[width=\linewidth]{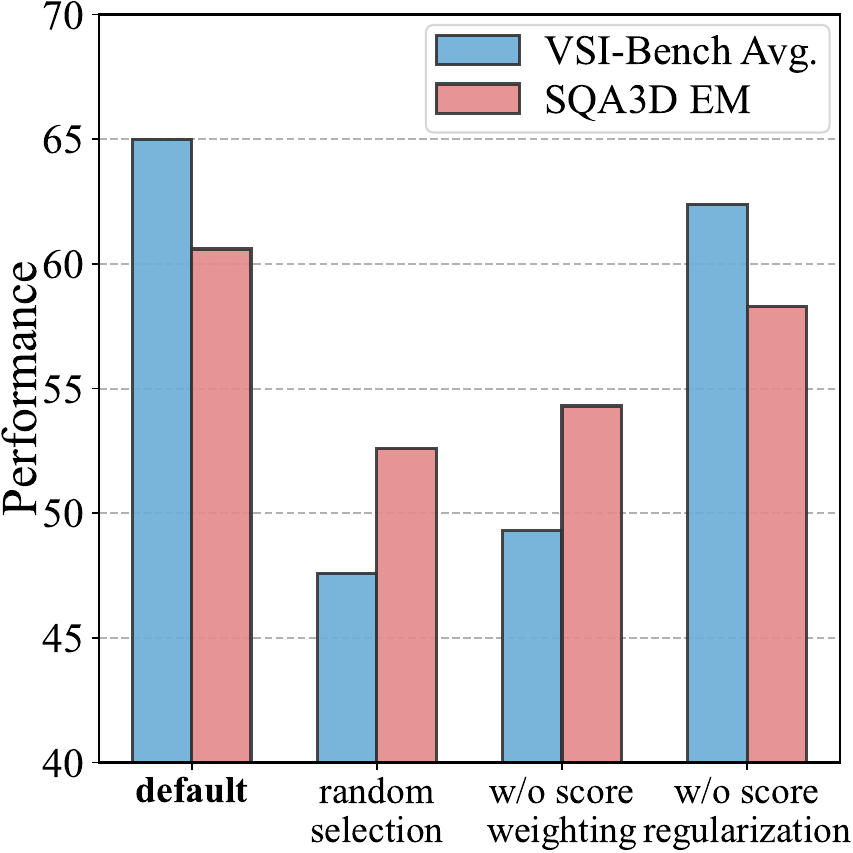}
        \caption{Delta token selection.}
        \label{fig:ablate_token_selection}
    \end{subfigure}
    \caption{\textbf{Component ablations.}
    Effects of view compensation and delta token selection on VSI-Bench and SQA3D.}
    \label{fig:ablation_analysis}
\end{figure}

\Cref{fig:ablate_token_selection} compares the default selector with random selection and two score ablations.
Random selection causes a large drop, especially on VSI-Bench, showing the importance of selecting task-relevant intermediate patches.
Removing score weighting performs only slightly better than random selection, supporting its role in retaining discriminative delta representations.
Removing score regularization causes a smaller but consistent degradation on both benchmarks, supporting its contribution to sparse and budget-controlled selection.
The default model performs best across both datasets, indicating that selection, weighting, and regularization work jointly.

\section{Conclusions}
\label{sec:conclusion}
We present \modelname{}, a visual-token-efficient framework for spatial reasoning from moving-camera videos under a limited MLLM visual context.
It retains uniformly sampled keyframes as full visual and geometry observations, while representing intermediate-frame geometry with compact View-Compensated Delta tokens.
Structured affine relations directly condition reference geometry tokens before target-token scoring, enabling denser observations without passing every frame as a full visual sequence to the MLLM.
Experiments show strong or leading performance across spatial understanding and 3D captioning benchmarks, while end-to-end profiling, matched training-stage comparisons, and component ablations support the efficiency and key designs of \modelname{}.
Qualitative results further indicate that selected deltas often focus on newly visible regions.
We discuss the limitations and future directions in the Appendix.

\section*{Acknowledgements}
We sincerely thank the anonymous reviewers and chairs for their efforts and constructive suggestions, which have greatly helped us improve the manuscript. 
This work was supported in part by the National Natural Science Foundation of China under Grant Nos. 62606126, 624B2088; and by the project of Pengcheng Laboratory (PCL2025A14).

\bibliography{aaai2027}

@String(ICCV= {Int. Conf. Comput. Vis.})

@String(ICCV  = {ICCV})

@inproceedings{VGGT_2025,
  title={Vggt: Visual geometry grounded transformer},
  author={Wang, Jianyuan and Chen, Minghao and Karaev, Nikita and Vedaldi, Andrea and Rupprecht, Christian and Novotny, David},
  booktitle={Proceedings of the Computer Vision and Pattern Recognition Conference},
  pages={5294--5306},
  year={2025}
}

@article{GPT-4o_2024,
  title={Gpt-4o system card},
  author={Hurst, Aaron and Lerer, Adam and Goucher, Adam P and Perelman, Adam and Ramesh, Aditya and Clark, Aidan and Ostrow, AJ and Welihinda, Akila and Hayes, Alan and Radford, Alec and others},
  journal={arXiv preprint arXiv:2410.21276},
  year={2024}
}

@article{Gemini-1.5_2024,
  title={Gemini 1.5: Unlocking multimodal understanding across millions of tokens of context},
  author={Team, Gemini and Georgiev, Petko and Lei, Ving Ian and Burnell, Ryan and Bai, Libin and Gulati, Anmol and Tanzer, Garrett and Vincent, Damien and Pan, Zhufeng and Wang, Shibo and others},
  journal={arXiv preprint arXiv:2403.05530},
  year={2024}
}

@article{InternVL2.5_2024,
  title={Expanding performance boundaries of open-source multimodal models with model, data, and test-time scaling},
  author={Chen, Zhe and Wang, Weiyun and Cao, Yue and Liu, Yangzhou and Gao, Zhangwei and Cui, Erfei and Zhu, Jinguo and Ye, Shenglong and Tian, Hao and Liu, Zhaoyang and others},
  journal={arXiv preprint arXiv:2412.05271},
  year={2024}
}

@inproceedings{
LongVILA_2025,
title={Long{VILA}: Scaling Long-Context Visual Language Models for Long Videos},
author={Yukang Chen and Fuzhao Xue and Dacheng Li and Qinghao Hu and Ligeng Zhu and Xiuyu Li and Yunhao Fang and Haotian Tang and Shang Yang and Zhijian Liu and Yihui He and Hongxu Yin and Pavlo Molchanov and Jan Kautz and Linxi Fan and Yuke Zhu and Yao Lu and Song Han},
booktitle={The Thirteenth International Conference on Learning Representations},
year={2025},
}

@article{
LLaVA-OneVision_2025,
title={{LL}a{VA}-OneVision: Easy Visual Task Transfer},
author={Bo Li and Yuanhan Zhang and Dong Guo and Renrui Zhang and Feng Li and Hao Zhang and Kaichen Zhang and Peiyuan Zhang and Yanwei Li and Ziwei Liu and Chunyuan Li},
journal={Transactions on Machine Learning Research},
issn={2835-8856},
year={2025},
}

@article{
    LLaVA-Video_2025,
    title={{LL}a{VA}-Video: Video Instruction Tuning With Synthetic Data},
    author={Yuanhan Zhang and Jinming Wu and Wei Li and Bo Li and Zejun MA and Ziwei Liu and Chunyuan Li},
    journal={Transactions on Machine Learning Research},
    issn={2835-8856},
    year={2025},
}

@article{Qwen2.5VL_2025,
  title={Qwen2.5-vl technical report},
  author={Bai, Shuai and Chen, Keqin and Liu, Xuejing and Wang, Jialin and Ge, Wenbin and Song, Sibo and Dang, Kai and Wang, Peng and Wang, Shijie and Tang, Jun and others},
  journal={arXiv preprint arXiv:2502.13923},
  year={2025}
}

@article{BAGEL_2025,
  title={Emerging properties in unified multimodal pretraining},
  author={Deng, Chaorui and Zhu, Deyao and Li, Kunchang and Gou, Chenhui and Li, Feng and Wang, Zeyu and Zhong, Shu and Yu, Weihao and Nie, Xiaonan and Song, Ziang and others},
  journal={arXiv preprint arXiv:2505.14683},
  year={2025}
}

@article{SAT-LLaVA-Video_2024,
  title={Learning from Videos for 3D World: Enhancing MLLMs with 3D Vision Geometry Priors},
  author={Zheng, Duo and Huang, Shijia and Li, Yanyang and Wang, Liwei},
  journal={arXiv preprint arXiv:2505.24625},
  year={2025}
}

@article{SPAR_2025,
  title={From flatland to space: Teaching vision-language models to perceive and reason in 3d},
  author={Zhang, Jiahui and Chen, Yurui and Zhou, Yanpeng and Xu, Yueming and Huang, Ze and Mei, Jilin and Chen, Junhui and Yuan, Yu-Jie and Cai, Xinyue and Huang, Guowei and others},
  journal={arXiv preprint arXiv:2503.22976},
  year={2025}
}

@article{3DThinker_2025,
  title={Think with 3d: Geometric imagination grounded spatial reasoning from limited views},
  author={Chen, Zhangquan and Zhang, Manyuan and Yu, Xinlei and Luo, Xufang and Sun, Mingze and Pan, Zihao and Feng, Yan and Pei, Peng and Cai, Xunliang and Huang, Ruqi},
  journal={arXiv preprint arXiv:2510.18632},
  year={2025}
}

@inproceedings{
VG-LLM_2025,
title={Learning from Videos for 3D World: Enhancing {MLLM}s with 3D Vision Geometry Priors},
author={Duo Zheng and Shijia Huang and Yanyang Li and Liwei Wang},
booktitle={The Thirty-ninth Annual Conference on Neural Information Processing Systems},
year={2025},
}

@inproceedings{
Spatial-MLLM_2025,
title={Spatial-{MLLM}: Boosting {MLLM} Capabilities in Visual-based Spatial Intelligence},
author={Diankun Wu and Fangfu Liu and Yi-Hsin Hung and Yueqi Duan},
booktitle={The Thirty-ninth Annual Conference on Neural Information Processing Systems},
year={2025},
}

@inproceedings{
GS-Reasoner_2026,
title={Reasoning in Space via Grounding in the World},
author={Chen, Yiming and Qi, Zekun and Zhang, Wenyao and Jin, Xin and Zhang, Li and Liu, Peidong},
booktitle={The Fourteenth International Conference on Learning Representations},
year={2026},
}

@article{3D-LLM_2023,
  title={3d-llm: Injecting the 3d world into large language models},
  author={Hong, Yining and Zhen, Haoyu and Chen, Peihao and Zheng, Shuhong and Du, Yilun and Chen, Zhenfang and Gan, Chuang},
  journal={Advances in Neural Information Processing Systems},
  volume={36},
  pages={20482--20494},
  year={2023}
}

@inproceedings{LL3DA_2024,
  title={Ll3da: Visual interactive instruction tuning for omni-3d understanding reasoning and planning},
  author={Chen, Sijin and Chen, Xin and Zhang, Chi and Li, Mingsheng and Yu, Gang and Fei, Hao and Zhu, Hongyuan and Fan, Jiayuan and Chen, Tao},
  booktitle={Proceedings of the IEEE/CVF conference on computer vision and pattern recognition},
  pages={26428--26438},
  year={2024}
}

@inproceedings{
Chat-Scene_2024,
  title={Chat-scene: Bridging 3d scene and large language models with object identifiers},
author={Haifeng Huang and Yilun Chen and Zehan Wang and Rongjie Huang and Runsen Xu and Tai Wang and Luping Liu and Xize Cheng and Yang Zhao and Jiangmiao Pang and Zhou Zhao},
booktitle={The Thirty-eighth Annual Conference on Neural Information Processing Systems},
year={2024},
}

@inproceedings{3D-LLaVA_2025,
  title={3d-llava: Towards generalist 3d lmms with omni superpoint transformer},
  author={Deng, Jiajun and He, Tianyu and Jiang, Li and Wang, Tianyu and Dayoub, Feras and Reid, Ian},
  booktitle={Proceedings of the Computer Vision and Pattern Recognition Conference},
  pages={3772--3782},
  year={2025}
}

@inproceedings{Video-3D-LLM_2025,
  title={Video-3d llm: Learning position-aware video representation for 3d scene understanding},
  author={Zheng, Duo and Huang, Shijia and Wang, Liwei},
  booktitle={Proceedings of the Computer Vision and Pattern Recognition Conference},
  pages={8995--9006},
  year={2025}
}

@article{Oryx_2024,
  title={Oryx mllm: On-demand spatial-temporal understanding at arbitrary resolution},
  author={Liu, Zuyan and Dong, Yuhao and Liu, Ziwei and Hu, Winston and Lu, Jiwen and Rao, Yongming},
  journal={arXiv preprint arXiv:2409.12961},
  year={2024}
}

@inproceedings{Scan2Cap_2021,
  title={Scan2cap: Context-aware dense captioning in rgb-d scans},
  author={Chen, Zhenyu and Gholami, Ali and Nie{\ss}ner, Matthias and Chang, Angel X},
  booktitle={Proceedings of the IEEE/CVF conference on computer vision and pattern recognition},
  pages={3193--3203},
  year={2021}
}

@article{LLaVA-3D_2024,
  title={Llava-3d: A simple yet effective pathway to empowering lmms with 3d-awareness},
  author={Zhu, Chenming and Wang, Tai and Zhang, Wenwei and Pang, Jiangmiao and Liu, Xihui},
  journal={arXiv preprint arXiv:2409.18125},
  year={2024}
}

@article{Grounded-3D-LLM_2024,
  title={Grounded 3d-llm with referent tokens},
  author={Chen, Yilun and Yang, Shuai and Huang, Haifeng and Wang, Tai and Xu, Runsen and Lyu, Ruiyuan and Lin, Dahua and Pang, Jiangmiao},
  journal={arXiv preprint arXiv:2405.10370},
  year={2024}
}

@inproceedings{D3Net_2022,
  title={D 3 net: A unified speaker-listener architecture for 3d dense captioning and visual grounding},
  author={Chen, Dave Zhenyu and Wu, Qirui and Nie{\ss}ner, Matthias and Chang, Angel X},
  booktitle={European Conference on Computer Vision},
  pages={487--505},
  year={2022},
  organization={Springer}
}

@misc{
SpaceR_2026,
title={SpaceR: Reinforcing {MLLM}s in Video Spatial Reasoning},
author={Kun Ouyang and Yuanxin Liu and Haoning Wu and Yi Liu and Hao Zhou and Fandong Meng and Jie Zhou and Xu Sun},
year={2026},
}

@article{Ross3d_2025,
  title={Ross3d: Reconstructive visual instruction tuning with 3d-awareness},
  author={Wang, Haochen and Zhao, Yucheng and Wang, Tiancai and Fan, Haoqiang and Zhang, Xiangyu and Zhang, Zhaoxiang},
  journal={arXiv preprint arXiv:2504.01901},
  year={2025}
}

@inproceedings{vsi-bench_2025,
  title={Thinking in space: How multimodal large language models see, remember, and recall spaces},
  author={Yang, Jihan and Yang, Shusheng and Gupta, Anjali W and Han, Rilyn and Fei-Fei, Li and Xie, Saining},
  booktitle={Proceedings of the Computer Vision and Pattern Recognition Conference},
  pages={10632--10643},
  year={2025}
}

@article{sqa3d_2022,
  title={Sqa3d: Situated question answering in 3d scenes},
  author={Ma, Xiaojian and Yong, Silong and Zheng, Zilong and Li, Qing and Liang, Yitao and Zhu, Song-Chun and Huang, Siyuan},
  journal={arXiv preprint arXiv:2210.07474},
  year={2022}
}

@inproceedings{LLaVA-Hound_2025,
  title={Direct preference optimization of video large multimodal models from language model reward},
  author={Zhang, Ruohong and Gui, Liangke and Sun, Zhiqing and Feng, Yihao and Xu, Keyang and Zhang, Yuanhan and Fu, Di and Li, Chunyuan and Hauptmann, Alexander G and Bisk, Yonatan and others},
  booktitle={Proceedings of the 2025 Conference of the Nations of the Americas Chapter of the Association for Computational Linguistics: Human Language Technologies (Volume 1: Long Papers)},
  pages={694--717},
  year={2025}
}

@article{ASIFT_2009,
  title={ASIFT: A new framework for fully affine invariant image comparison},
  author={Morel, Jean-Michel and Yu, Guoshen},
  journal={SIAM journal on imaging sciences},
  volume={2},
  number={2},
  pages={438--469},
  year={2009},
  publisher={SIAM}
}

@inproceedings{ScanQA_2022,
  title={Scanqa: 3d question answering for spatial scene understanding},
  author={Azuma, Daichi and Miyanishi, Taiki and Kurita, Shuhei and Kawanabe, Motoaki},
  booktitle={proceedings of the IEEE/CVF conference on computer vision and pattern recognition},
  pages={19129--19139},
  year={2022}
}

@article{deepseek-r1_2025,
    author = "Guo, Daya and Yang, Dejian and Zhang, Haowei and Song, Junxiao and Zhang, Ruoyu and Xu, Runxin and Zhu, Qihao and Ma, Shirong and Wang, Peiyi and Bi, Xiao and others",
    title = "DeepSeek-R1 incentivizes reasoning in LLMs through reinforcement learning",
    journal = "Nature",
    number = "8081",
    doi = "10.1038/s41586-025-09422-z",
    volume = "645",
    pages = "633--638",
    year = "2025",
    issn = "1476-4687",
    DA = "2025/09/01"
}

@article{grpo_2024,
  title={Deepseekmath: Pushing the limits of mathematical reasoning in open language models},
  author={Shao, Zhihong and Wang, Peiyi and Zhu, Qihao and Xu, Runxin and Song, Junxiao and Bi, Xiao and Zhang, Haowei and Zhang, Mingchuan and Li, YK and Wu, Yang and others},
  journal={arXiv preprint arXiv:2402.03300},
  year={2024}
}

@inproceedings{
3DRS_2025,
title={3{DRS}: {MLLM}s Need 3D-Aware Representation Supervision for Scene Understanding},
author={Xiaohu Huang and Jingjing Wu and Qunyi Xie and Kai Han},
booktitle={The Thirty-ninth Annual Conference on Neural Information Processing Systems},
year={2025},
}

@article{H264_2003,
  title={Overview of the H. 264/AVC video coding standard},
  author={Wiegand, Thomas and Sullivan, Gary J and Bjontegaard, Gisle and Luthra, Ajay},
  journal={IEEE Transactions on circuits and systems for video technology},
  volume={13},
  number={7},
  pages={560--576},
  year={2003},
  publisher={IEEE}
}

@inproceedings{
RLT_2024,
title={Don't Look Twice: Faster Video Transformers with Run-Length Tokenization},
author={Rohan Choudhury and Guanglei Zhu and Sihan Liu and Koichiro Niinuma and Kris M. Kitani and Laszlo Attila Jeni},
booktitle={The Thirty-eighth Annual Conference on Neural Information Processing Systems},
year={2024},
}

@article{video-token-mergin_2024,
  title={Video token merging for long-form video understanding},
  author={Lee, Seon-Ho and Wang, Jue and Zhang, Zhikang and Fan, David and Li, Xinyu},
  journal={arXiv preprint arXiv:2410.23782},
  year={2024}
}

@inproceedings{vidtome_2024,
  title={Vidtome: Video token merging for zero-shot video editing},
  author={Li, Xirui and Ma, Chao and Yang, Xiaokang and Yang, Ming-Hsuan},
  booktitle={Proceedings of the IEEE/CVF Conference on Computer Vision and Pattern Recognition},
  pages={7486--7495},
  year={2024}
}

@article{spatial_reasoning_survey_2025,
  title={Multimodal spatial reasoning in the large model era: A survey and benchmarks},
  author={Zheng, Xu and Dongfang, Zihao and Jiang, Lutao and Zheng, Boyuan and Guo, Yulong and Zhang, Zhenquan and Albanese, Giuliano and Yang, Runyi and Ma, Mengjiao and Zhang, Zixin and others},
  journal={arXiv preprint arXiv:2510.25760},
  year={2025}
}

@inproceedings{Objectrelator_2025,
  title={Objectrelator: Enabling cross-view object relation understanding across ego-centric and exo-centric perspectives},
  author={Fu, Yuqian and Wang, Runze and Ren, Bin and Sun, Guolei and Gong, Biao and Fu, Yanwei and Paudel, Danda Pani and Huang, Xuanjing and Van Gool, Luc},
  booktitle={2025 IEEE/CVF International Conference on Computer Vision (ICCV)},
  pages={6530--6540},
  year={2025},
  organization={IEEE}
}

@inproceedings{AffIn-Space_2026,
  title={AffIn-Space: Learning Affine-Invariant Representations for 3D Spatial Understanding with MLLMs},
  author={Lu, Zhenyu and Li, Liupeng and Wang, Jinpeng and Kang, Haoqian and Zhang, Manyuan and Feng, Yan and Chen, Ke and Wang, Yaowei},
  booktitle={Forty-third International Conference on Machine Learning},
  year={2026}
}

@article{CVSearch_2026,
  title={CVSearch: Empowering Multimodal LLMs with Cognitive Visual Search for High-Resolution Image Perception},
  author={Li, Liupeng and Kang, Haoqian and Lu, Zhenyu and Wang, Jinpeng and Chen, Bin and Chen, Ke and Wang, Yaowei},
  journal={arXiv preprint arXiv:2605.23655},
  year={2026}
}

@inproceedings{CoPRS_2026,
  title={Coprs: Learning positional prior from chain-of-thought for reasoning segmentation},
  author={Lu, Zhenyu and Li, Liupeng and Wang, Jinpeng and Feng, Yan and Chen, Bin and Chen, Ke and Wang, Yaowei},
  booktitle={International Conference on Learning Representations},
  volume={2026},
  pages={37940--37959},
  year={2026}
}

\appendix

\section{Limitations and Future Work}
\label{sec:limitations}

Although \modelname{} improves the performance--efficiency tradeoff by representing intermediate frames with compact delta tokens, it uses fixed \(K\) and \(S_{\Delta}\) values for each benchmark.
Larger budgets can retain richer spatial evidence but increase token and geometry-processing costs, while smaller budgets may omit task-relevant changes.
Adaptive allocation based on scene content, questions, and motion patterns remains an important future direction.

\modelname{} also relies on pose-derived affine relations between adjacent views.
Noisy pose representations, rapid or large-baseline camera motion, dynamic objects, and non-rigid changes may reduce compensation quality and cause viewpoint variation to receive high delta scores.
Our evaluations mainly cover indoor scenes with predominantly static content, so effectiveness in outdoor, large-scale, and highly dynamic environments remains underexplored.

Finally, all observed frames are still processed by VGGT-1B, although only keyframes undergo full 2D visual encoding and only keyframe and delta representations enter the MLLM.
The upstream geometry cost therefore grows with video length, which may limit scaling to ultra-long videos.
Future work can explore selective geometry processing and persistent scene-level memory for accumulating evidence across distant views.
The current experiments also instantiate \modelname{} only with Qwen2.5-VL and VGGT-1B, leaving its generality across other visual and geometry backbones for future study.

\section{Details of SFT and GRPO Training}
\label{sec:training_details}

\subsubsection{Reward Calculation.}
Following~\citet{Spatial-MLLM_2025}, given a predicted answer \(\mathcal{A}_{\mathrm{pred}}\) and ground-truth answer \(\mathcal{A}_{\mathrm{gt}}\), the reward consists of a format reward \(\mathcal{R}_{\mathrm{format}}\) and a task-specific reward:
{%
    \SetEqBlank
    \begin{equation}
    \begin{gathered}
\operatorname{Reward}
\left(
\mathcal{A}_{\mathrm{pred}},
\mathcal{A}_{\mathrm{gt}}
\right)
=
\lambda_1 \mathcal{R}_{\mathrm{format}}
\\ +
\lambda_2
\begin{cases}
\mathcal{R}_{\mathrm{MC}}, & \text{multiple-choice}, \\
\mathcal{R}_{\mathrm{MRA}}, & \text{numerical}, \\
\mathcal{R}_{\mathrm{Verbal}}, & \text{verbal}.
\end{cases}
    \end{gathered}
    \end{equation}
}\noindent\ignorespaces
Both \(\lambda_1\) and \(\lambda_2\) are set to 1.
For multiple-choice questions, we use exact matching:
{%
    \SetEqBlank
    \begin{equation}
    \begin{gathered}
\mathcal{R}_{\mathrm{MC}}
\left(
\mathcal{A}_{\mathrm{pred}},
\mathcal{A}_{\mathrm{gt}}
\right)
=
\mathbb{I}
\left(
\psi(\mathcal{A}_{\mathrm{pred}})
=
\psi(\mathcal{A}_{\mathrm{gt}})
\right),
    \end{gathered}
    \end{equation}
}\noindent\ignorespaces
where \(\psi(\cdot)\) performs answer normalization through whitespace stripping and \(\mathbb{I}(\cdot)\) denotes the indicator function.
For numerical tasks, we compute mean relative accuracy:
{%
    \SetEqBlank
    \begin{equation}
    \begin{gathered}
\mathcal{R}_{\mathrm{MRA}}
\left(
\mathcal{A}_{\mathrm{pred}},
\mathcal{A}_{\mathrm{gt}}
\right)
=
\frac{1}{|\mathcal{T}|}
\sum_{\tau\in\mathcal{T}}
\mathbb{I}
\left(
\frac{
\left|
\alpha(\mathcal{A}_{\mathrm{pred}})
-
\alpha(\mathcal{A}_{\mathrm{gt}})
\right|
}{
\left|
\alpha(\mathcal{A}_{\mathrm{gt}})
\right|
+
\epsilon
}
<
\tau
\right),
    \end{gathered}
    \end{equation}
}\noindent\ignorespaces
where \(\alpha(\cdot)\) normalizes numerical values, \(\epsilon=10^{-8}\) prevents division by zero, and \(\mathcal{T}=\{0.50,0.55,\ldots,0.95\}\) defines the accuracy thresholds.
For verbal-answer questions, we use the normalized Levenshtein ratio:
{%
    \SetEqBlank
    \begin{equation}
    \begin{gathered}
\mathcal{R}_{\mathrm{Verbal}}
\left(
\mathcal{A}_{\mathrm{pred}},
\mathcal{A}_{\mathrm{gt}}
\right)
=
1
-
\frac{
D_{\mathrm{Lev}}
\left(
\phi(\mathcal{A}_{\mathrm{pred}}),
\phi(\mathcal{A}_{\mathrm{gt}})
\right)
}{
\left|
\phi(\mathcal{A}_{\mathrm{pred}})
\right|
+
\left|
\phi(\mathcal{A}_{\mathrm{gt}})
\right|
},
    \end{gathered}
    \end{equation}
}\noindent\ignorespaces
where \(D_{\mathrm{Lev}}\) denotes the Levenshtein edit distance and \(\phi(\cdot)\) is the text normalization function.
We use the implementation provided by the \textit{Levenshtein} library.
Following Spatial-MLLM, we also apply its reasoning-length reward in addition to the format and task-specific rewards.

For VSI-Bench, we apply \(\mathcal{R}_{\mathrm{MC}}\) and \(\mathcal{R}_{\mathrm{MRA}}\) to its multiple-choice and numerical questions, respectively.
For ScanQA and SQA3D, we use \(\mathcal{R}_{\mathrm{Verbal}}\) for open-ended answers.

\subsubsection{Scan2Cap Reward.}
Spatial-MLLM does not provide a dedicated reward for dense captioning.
For Scan2Cap, we use the sentence-level CIDEr-D score between the generated caption and all available reference captions as the task-specific reward.
The score is normalized to the same range as the other task rewards.
CIDEr-D provides graded supervision based on informative phrase overlap and is less sensitive than exact matching or edit distance to valid differences in caption wording.
The same format and reasoning-length rewards are retained.

\end{document}

\usepackage{bibentry}

\begin{document}

\maketitle

\end{document}